\pdfoutput=1
\documentclass[10pt]{article}

\usepackage[preprint]{tmlr}

\usepackage{amsmath,amsfonts,bm}

\def\eqref#1{equation~\ref{#1}}

\def\1{\bm{1}}

\def\vz{{\bm{z}}}

\DeclareMathAlphabet{\mathsfit}{\encodingdefault}{\sfdefault}{m}{sl}
\SetMathAlphabet{\mathsfit}{bold}{\encodingdefault}{\sfdefault}{bx}{n}

\DeclareMathOperator*{\argmin}{arg\,min}

\newif\ifnumberedcites
\numberedcitestrue
\ifnumberedcites\setcitestyle{numbers,square,comma}\fi
\usepackage{hyperref}
\usepackage{url}
\usepackage{graphicx}
\usepackage{booktabs}
\usepackage{multirow}
\usepackage{xcolor}
\graphicspath{{figures/}}

\newcommand{\qwen}{Qwen3-8B}
\newcommand{\trustgate}{TrustGate}
\newcommand{\codeurl}{\url{https://doi.org/10.5281/zenodo.24692723}}

\title{Confident, Not Calibrated: Auditing System-One Decision Models and LLMs for Automated
  Triage\thanks{The author used an AI assistant (Claude, Anthropic) to help edit the text, write
  analysis code and check references. All experiments, numbers and claims were checked by the
  author, who takes full responsibility for the content.}}

\author{\name Nikhilesh Narkhede \email narkhede.nikhilesh@gmail.com \\
      \addr Independent Researcher}

\def\month{MM}
\def\year{YYYY}
\def\openreview{\url{https://openreview.net/forum?id=XXXX}}

\begin{document}
\maketitle

\begin{abstract}
Decision models that return a probability for every option in a single forward pass are being built to automate
choices such as routing a support ticket, acting only when they are confident. That only works if their
probabilities are calibrated, meaning that 90\% confidence is right about 9 times in 10. We present an independent
audit of this confidence for Laya, an open System-One decision model, on CLINC150, Banking77 and MASSIVE (11
languages, 35 configurations), and compare it on the same items with an open LLM, Qwen3-8B. Laya is confident but
not calibrated, and in no consistent direction: its probabilities are too low on one benchmark and too high on the
others, and its own shipped temperatures make them worse in both directions. Its answers change with the order of
the options (only 28\% of items keep their answer across 11 orderings), its accuracy falls from 79\% to 46\% between
20 and 40 options, and it fails silently in low-resource languages (17\% accuracy at 69\% confidence on Khmer).
Qwen3-8B is 6 to 34 points more accurate and consistently over-confident, but its stated confidence ranks answers
worse than Laya's on four of five datasets, and the best-calibrated signal, agreement between repeated answers,
cannot certify any automation. A cascade from Laya to the LLM saves 11 to 49\% of LLM compute at equal or better
accuracy, but only where Laya is itself competent. We recommend recalibrating per deployment, gating automation on
risk-controlled thresholds, and judging confidence by ranking and certified coverage rather than calibration error
alone. Code: \codeurl.
\end{abstract}

\section{Introduction}
\label{sec:intro}

Imagine a support system that reads each incoming ticket, picks the team that should handle it, and sends it there
without a person looking, but only when the model is at least 90\% sure. A new class of models is built for exactly
this. We call them \emph{System-One decision models}: given a text and a typed question (choose one of $K$ options,
give a score, answer yes or no), they return a probability for every option in a single forward pass, without
generating text. They are fast, their outputs are always valid, and their probabilities are presented as calibrated.
In September 2026 a closed model of this kind, Jev, was announced without a technical report
\citep{typesafe2026jev}, and an open one, Laya, was released with its weights, code and self-reported benchmarks
\citep{laya}.

In such a system the probability is not a detail; it is the control signal. A probability is \emph{calibrated} when
it means what it says: among tickets routed with 90\% confidence, about 9 in 10 should be routed correctly. If the
probabilities are too high, wrong decisions are automated without warning; if they are too low, work that could be
automated is sent to people. Either way the errors are silent: a misrouted ticket looks exactly like a correctly
routed one, and a request that fits none of the options is still sent to some team. How far such a model can be
trusted therefore depends less on its accuracy than on whether its confidence separates the decisions it gets right
from those it gets wrong.

This has not been checked independently. Jev's claims cannot be verified from outside, and Laya's calibration is
reported by its developers on their own tasks. Work on cascades, which send easy inputs to a cheap model and hard
ones to an expensive model, likewise builds on the assumption that a usable confidence signal exists or can be
learned \citep{chen2023frugalgpt,jitkrittum2023cascade,zhang2026cauc}. Whether the shipped probabilities of a released
decision model can be used as they are, and whether an LLM offers a better signal, is an open question.

We answer it with an independent audit of Laya. We read its exact outputs rather than its rounded public ones and
test it on three public benchmarks: CLINC150 \citep{larson2019clinc}, Banking77 \citep{casanueva2020banking77} with 5
to 77 options, and MASSIVE \citep{fitzgerald2023massive} in 11 languages, 35 configurations in total. We compare it on
the same items with an open LLM, \qwen{} \citep{qwen2025qwen3}, under three ways of reading an LLM's confidence, and
we evaluate a cascade that sends each ticket to Laya first and to the LLM only when Laya is unsure, with thresholds
that carry a statistical guarantee. We ask four questions. Is the shipped confidence calibrated, and can a simple
correction fix it (RQ1)? How does it compare with an LLM's confidence (RQ2)? Does a fast-model-first cascade save
compute without losing accuracy (RQ3)? Does confidence warn when inputs shift (RQ4)? We also test whether the
decisions themselves stay stable when the options are reordered, reworded or multiplied.

The answers are sobering. Laya's probabilities are confident but not calibrated, and in no consistent direction:
they are too low on CLINC150 in 15 of 16 configurations and too high on almost every Banking77 and MASSIVE
configuration, and Laya's own shipped temperatures make them worse in both directions
(Section~\ref{sec:calibration}, Figure~\ref{fig:temperature}). Its answers depend on how the options are shown:
only 28\% of items receive the same answer under 11 orderings of the same options, and accuracy falls from 0.79 to
0.46 between 20 and 40 options (Section~\ref{sec:stability}). In low-resource languages it fails silently: on Khmer
it is right 17\% of the time while 69\% sure, and even after recalibration its confidence barely tells right from
wrong (Section~\ref{sec:shift}). \qwen{} is 6 to 34 points more accurate and wrong in a predictable direction, but
the most intuitive LLM signals mislead: stated confidence ranks answers worse than Laya's on four of five datasets,
and agreement between repeated answers has the lowest calibration error yet certifies no automation at all
(Section~\ref{sec:llm}). A cascade saves 11 to 49\% of LLM compute at equal or better accuracy, but only where Laya is
itself competent (Section~\ref{sec:cascade}).

Our contributions are:
\begin{itemize}
  \item \textbf{An independent calibration audit of a System-One decision model}: exact outputs of Laya on
        three benchmarks, 11 languages and 35 configurations, showing that the direction of its miscalibration
        depends on the task, the prompt and the checkpoint, and that its shipped temperatures miscorrect in both
        directions.
  \item \textbf{Evidence that the decisions themselves are fragile}: sensitivity to option order, with a pull
        towards the last option, to wording, and to the number of options, where accuracy drops sharply in step with
        the truncation of options.
  \item \textbf{A matched comparison with three LLM confidence signals}, showing that low calibration error can
        mislead: the best-calibrated signal is the least useful for deciding what to automate.
  \item \textbf{A risk-controlled cascade analysis} that quantifies compute savings, coverage cost and out-of-scope
        leakage when thresholds carry a statistical guarantee.
  \item \textbf{Practical recommendations and \trustgate{}}, an open toolkit that reproduces the full audit on one
        consumer GPU at no API cost (\codeurl; \citealp{narkhede2026trustgate}).
\end{itemize}

\section{Background and Related Work}
\label{sec:background}

\subsection{System-One decision models}
Laya \citep{laya} encodes the question, its options and the input with a ModernBERT-large encoder
\citep{warner2025modernbert} for English or an mmBERT-base encoder \citep{marone2026mmbert} for other languages,
scores each option with a small decision head, and returns a softmax over the option scores. It is trained with
reinforcement learning against strictly proper scoring rules (the developers call this RLCD), and ships a temperature
per question type and number of options that is applied before probabilities are returned. The question and all its
options share a fixed token budget (192 tokens for the English checkpoint, 256 for the multilingual one); the
project's documentation notes that once options overflow it, from about 20 options with short descriptions, every
option is trimmed and similar labels can reach the model reading the same. Laya also returns a confidence score, one
minus the normalised entropy of the option distribution, and a separate act-or-escalate probability; on CLINC150 the
confidence score ranks predictions almost exactly like the maximum probability (AUROC 0.790 against 0.795), so we
report the latter. The closed model Jev \citep{typesafe2026jev} offers a similar interface without a technical
report. Laya's calibration is reported by its developers on their own tasks; we are not aware of an independent audit
of any System-One decision model.

\subsection{Calibration and how it is measured}
A classifier is calibrated when, among predictions made with confidence $p$, a fraction $p$ is correct. The expected
calibration error (ECE) bins predictions by confidence and averages the gap between accuracy and mean confidence
\citep{naeini2015ece}; it is biased upward by finite-sample noise and depends on the binning
\citep{nixon2019measuring,kumar2019verified}, which motivates debiased estimators \citep{kumar2019verified} and
proper scoring rules such as the Brier score \citep{brier1950} and the log score \citep{gneiting2007scoring}.
Temperature scaling, which divides the logits by one scalar fitted on held-out data, is the standard post-hoc
correction \citep{guo2017calibration}, and calibration often degrades under distribution shift
\citep{ovadia2019trust}. Most calibration audits study classifiers with a label set fixed at training time. A
decision model receives its options at inference time, so its calibration has to be assessed per task, prompt and
language, which is what we do.

\subsection{Selective prediction and risk control}
Selective prediction automates only inputs whose confidence exceeds a threshold and is evaluated by the trade-off
between coverage and risk, summarised by the area under the risk-coverage curve (AURC)
\citep{geifman2017selective,geifman2019bias}. The maximum softmax probability is also the standard baseline for
detecting misclassified and out-of-distribution inputs \citep{hendrycks2017baseline}. A threshold chosen to reach a
target accuracy on held-out data holds only on average; a Clopper-Pearson bound \citep{clopper1934} with a
multiple-testing correction over candidate thresholds turns it into a guarantee \citep{angelopoulos2025ltt}, and
\citet{shen2026certified} use such bounds to certify deferral thresholds for small language models. We apply the same
guarantee to a two-tier cascade by splitting the error budget between its tiers (Section~\ref{sec:thresholds}).

\subsection{LLM confidence and cascades}
An LLM's confidence can be read from answer-token probabilities \citep{kadavath2022know}, elicited verbally
\citep{tian2023just,xiong2024can}, or estimated from agreement between sampled answers
\citep{wang2023selfconsistency}. Findings on verbalized confidence differ with the setting: \citet{tian2023just}
found it better calibrated than token probabilities for large RLHF-tuned models, whereas \citet{xiong2024can} found
it over-confident. Cascades send each input to a cheap model first and to an expensive one only when needed
\citep{chen2023frugalgpt}; \citet{jitkrittum2023cascade} characterise when deferring on the cheap model's confidence
is optimal. Recent work improves the routing signal itself, by tuning the small model's confidence for deferral
\citep{rabanser2025gatekeeper}, mapping its uncertainty to a calibrated error probability before choosing the
escalation threshold \citep{kotte2026ucci}, or calibrating every model so that one threshold serves the whole cascade
\citep{zhang2026cauc}; \citet{moslem2026routing} survey routing and cascading. These methods build or assume a usable
routing signal. We ask whether the shipped confidence of a released fast model can serve as one, and measure what a
cascade saves when its thresholds carry a guarantee.

\subsection{Option-order sensitivity}
Prompted language models are sensitive to how options are presented: they favour labels that appear near the end of
a few-shot prompt \citep{zhao2021calibrate}, prefer particular option identifiers \citep{zheng2024notrobust}, and change
their answers when options are reordered \citep{pezeshkpour2024order}. These studies concern autoregressive models
that generate an option identifier. We test whether a decision model that scores all options jointly in a single
forward pass inherits the same sensitivity (Section~\ref{sec:stability}).

\section{Audit Protocol}
\label{sec:protocol}

\subsection{Models and exact outputs}
\textbf{Laya.} We audit the English and multilingual checkpoints of Laya 0.3.10 \citep{laya}, which use
ModernBERT-large \citep{warner2025modernbert} and mmBERT-base \citep{marone2026mmbert} encoders, run in fp32.
Laya's public interface applies Laya's own temperature and then rounds each probability to four decimals
(Appendix~\ref{app:implementation}). Both steps get in the way of a calibration audit. Rounding sends small
probabilities to exactly zero, which makes the negative log-likelihood infinite whenever the true option is among
them \citep{gneiting2007scoring}, and the applied temperature hides the logits on which post-hoc recalibration
operates \citep{platt1999probabilistic,guo2017calibration}. Because rigorous audits require access beyond a
model's public outputs \citep{casper2024blackbox}, we read the raw option logits through the same internal steps
that the interface uses, and on every run we check them against its public output: the largest difference is
$5\times10^{-5}$, the size of the rounding. This agreement holds in fp32 but not in bf16, consistent with the known
effect of limited precision and non-associative floating-point reductions on neural network outputs
\citep{yuan2025fp32,he2025nondeterminism}. From the same logits we derive three versions of the probabilities:
\emph{raw} (temperature 1), \emph{shipped} (divided by Laya's own temperature for the question's number of
options, which is what users receive) and \emph{refit} (divided by a temperature fitted on our calibration split
\citep{guo2017calibration}).

\textbf{\qwen{}.} We run \qwen{} \citep{qwen2025qwen3} locally with 4-bit NF4 weights \citep{dettmers2023qlora}
and read three confidence signals from the same prompt, which lists the options with identifiers. \emph{Exact
scores}: the model's probability of each identifier as the next token after the prompt ends in ``Answer:'',
renormalised over the $K$ identifiers, following work that reads language-model confidence from answer-token
probabilities on multiple-choice questions \citep{kadavath2022know}. Identifiers are A to Z, or zero-padded 01 to
77 when there are more than 26 options, so that no identifier is a prefix of another; identifiers that span
several tokens are scored exactly by multiplying the probabilities of their tokens. \emph{Verbalized confidence}:
the model answers ``\texttt{<id> | <0-100>}'' \citep{tian2023just,xiong2024can}; the stated confidence is placed
on the chosen option and the remainder is spread evenly over the others. \emph{Self-consistency}
\citep{wang2023selfconsistency}: the share of $n \in \{3, 5, 10\}$ answers that agree, with the answers drawn from
the exact score distribution. For single-token answers this is equivalent to temperature-1 sampling restricted to
the option identifiers, and it avoids generating answers, which was about 60 times slower on our hardware
(Section~\ref{sec:limitations}).

\subsection{Datasets, splits and contamination}
Table~\ref{tab:datasets} summarises the data. CLINC150 \citep{larson2019clinc} is evaluated as 10-way domain
classification, and its 1{,}000 out-of-scope test queries, which fit none of the domains, serve as a shift probe.
Banking77 \citep{casanueva2020banking77} is subsampled to $K \in \{5, 10, 20, 40, 77\}$ intents with fixed seeds
(three label sets at $K = 10$); test messages from the intents left out serve as out-of-scope inputs. MASSIVE 1.0
\citep{fitzgerald2023massive} is evaluated on its 18 scenarios in 11 languages, with the same English option
descriptions in every language. Temperatures and thresholds are fitted only on a calibration split (the validation
sets of CLINC150 and MASSIVE; for Banking77, which has none, a seeded part of its training set), and every reported
result comes from a separate test split. Because the LLM is slower, it is run on a seeded subsample of each split
(up to 1{,}000 calibration, 1{,}500 test and 500 out-of-scope items), and every comparison restricts all methods
to the same item ids. On contamination, Laya's repository declares Banking77 and MASSIVE as held out and lists a
customer-support ticket dataset as used in training, which we therefore do not use. CLINC150 is not mentioned; a
membership probe that compares accuracy on its training and test splits finds a gap of 0.023 (95\% CI
$[0.000, 0.046]$), too small to indicate memorisation, although a small effect cannot be excluded. \qwen{}'s
training data is not documented at this level and probably includes these public datasets, which would favour it.

\begin{table}[t]
  \centering
  \caption{Data. Calibration and test sizes are per configuration; LLM runs use a matched subsample.}
  \label{tab:datasets}
  \small
  \begin{tabular}{llrrrl}
    \toprule
    Dataset & Task & $K$ & Calib. & Test & Out-of-scope \\
    \midrule
    CLINC150 & 10 domains & 10 & 3{,}000 & 4{,}500 & 1{,}000 queries \\
    Banking77 & intents & 5--77 & $\le$3{,}000 & 200--3{,}080 & held-out intents \\
    MASSIVE 1.0 & 18 scenarios, 11 locales & 18 & 2{,}033 & 2{,}974 & none \\
    \bottomrule
  \end{tabular}
\end{table}

\subsection{Metrics}
\textbf{Accuracy.} A prediction is the option with the highest probability, and its confidence is that
probability. Accuracy is the share of test items whose prediction is correct. It says nothing about confidence,
so we report it as context for the measures below.

\textbf{Calibration error.} A model is calibrated when, among predictions made with confidence $p$, a fraction
$p$ is correct. The expected calibration error (ECE) groups test predictions into 15 equal-width confidence bins
and averages the gap between accuracy and mean confidence in each bin, weighted by the bin's share of predictions
\citep{naeini2015ece,guo2017calibration}; zero means perfectly calibrated. Because ECE is biased upward when bins
hold few items \citep{nixon2019measuring,kumar2019verified}, we also report the debiased L2 calibration error of
\citet{kumar2019verified}, which subtracts each bin's expected sampling noise (15 equal-mass bins).

\textbf{Ranking.} Calibration does not show whether confidence separates right from wrong predictions: a model
that gives every input the same confidence, equal to its accuracy, has zero ECE yet cannot flag any of its errors.
We therefore report the AUROC of confidence for separating correct from incorrect predictions: the probability
that a randomly chosen correct prediction receives higher confidence than a randomly chosen incorrect one, where
0.5 is chance and 1 is perfect \citep{hendrycks2017baseline}. Temperature scaling leaves predictions unchanged
and alters this ranking only slightly, so it can repair calibration but not ranking.

\textbf{Selective prediction.} To mirror automation, we sort test items by confidence and automate the most
confident fraction, the \emph{coverage}; the \emph{risk} is the error rate among the automated items. The area
under the risk-coverage curve (AURC) averages the risk over all coverage levels, so lower is better
\citep{geifman2017selective,geifman2019bias}. It rewards a model that is both accurate and ranks its errors last.

\textbf{Out-of-scope detection.} An input that fits none of the options still receives a prediction, so
confidence is the only signal that can flag it. We report the AUROC of confidence for separating in-scope from
out-of-scope inputs \citep{hendrycks2017baseline}, the share of out-of-scope inputs admitted by a threshold that
keeps 95\% of in-scope inputs, and, at each operating threshold (Section~\ref{sec:thresholds}), the share of
out-of-scope inputs that would be automated.

\subsection{Recalibration and thresholds}
\label{sec:thresholds}
\textbf{Recalibration.} For each configuration we fit one temperature on the calibration split
$\{(\vz_i, y_i)\}_{i=1}^{N}$, where $\vz_i$ are the option logits of item $i$ and $y_i$ its correct option:
\begin{equation}
  T^\star = \argmin_{T \in [0.05,\, 20]} \; -\frac{1}{N} \sum_{i=1}^{N} \log \mathrm{softmax}(\vz_i / T)_{y_i},
  \label{eq:temperature}
\end{equation}
the negative log-likelihood of the correct options \citep{guo2017calibration}. The refit probabilities are
$\mathrm{softmax}(\vz / T^\star)$. Dividing all of an item's logits by the same positive number preserves their
order, so recalibration never changes a prediction. The minimisation is a one-dimensional bounded search
(Appendix~\ref{app:implementation}).

\textbf{Thresholds.} Automation acts on an item when its confidence reaches a threshold. For a target accuracy
(0.90 or 0.95) we choose the threshold on the calibration split in two ways. A \emph{point} threshold is the
lowest one at which the accuracy of the automated calibration items reaches the target; it meets the target on
average and can fall short on new items. A \emph{risk-controlled} threshold is the lowest one at which a
one-sided Clopper-Pearson lower confidence bound \citep{clopper1934} on that accuracy reaches the target. We
evaluate at most 50 candidate thresholds (quantiles of the calibration confidences) and apply a Bonferroni
correction across them, so that for items drawn from the same distribution the target holds with probability at
least $1 - \delta$, $\delta = 0.05$, following the risk-coverage view of \citet{geifman2017selective} and the
multiple-testing logic of Learn-then-Test \citep{angelopoulos2025ltt}. For a cascade, $\delta$ is further split
between its two tiers. If no candidate qualifies, nothing is automated.

\subsection{Statistics and compute}
\textbf{Statistics.} Confidence intervals come from 1{,}000 bootstrap resamples of the test items
\citep{efron1993bootstrap}. When methods are compared, all of them are evaluated on the same resampled items (a
paired bootstrap), so an interval reflects differences between methods rather than between samples. We report
percentile intervals for accuracy and AUROC, and basic (reverse-percentile) intervals \citep{davison1997bootstrap}
for ECE and its differences, because the finite-sample bias of ECE shifts its bootstrap distribution upward.

\textbf{Compute and reproducibility.} All experiments ran on one laptop GPU with 8~GB of memory at no API cost.
Latencies are per item on that GPU, marked as single-query medians (p50) or, where no single-query probe was run,
test-split throughput; they are comparable only within this setup. All sampling (label subsets, LLM subsamples,
bootstrap resamples and derived self-consistency) uses fixed seeds. Code, configurations and per-experiment
results: \codeurl.

\section{Is the Shipped Confidence Calibrated? (RQ1)}
\label{sec:calibration}

\begin{figure}[t]
  \centering
  \includegraphics[width=0.85\linewidth]{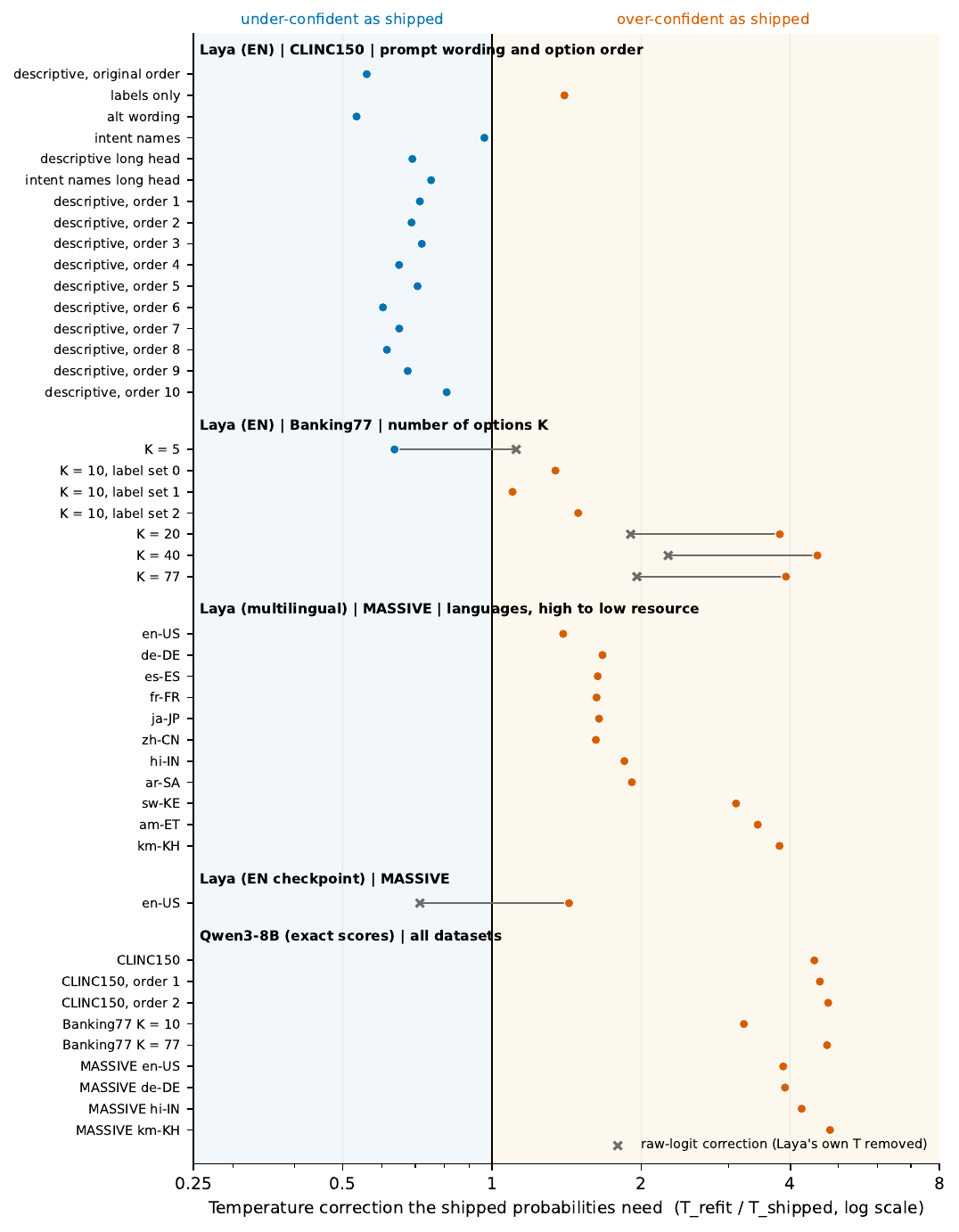}
  \caption{Direction of miscalibration as shipped. Each dot is one configuration; its horizontal position is the
  temperature correction $T^\star / T_\text{shipped}$ that its shipped probabilities need (log scale). Left of 1:
  under-confident; right of 1: over-confident. Grey crosses mark the correction for the raw logits where Laya's
  shipped temperature differs from 1, so the gap between cross and dot is the effect of the shipped temperature.
  Laya falls on both sides depending on dataset, prompt and checkpoint; \qwen{} is consistently over-confident.}
  \label{fig:temperature}
\end{figure}

Figure~\ref{fig:temperature} shows, for every configuration, the temperature correction its shipped probabilities
need, $T^\star / T_\text{shipped}$ (Equation~\ref{eq:temperature}): below 1 the shipped probabilities are
under-confident, above 1 over-confident. For Laya the direction depends on the setting. On CLINC150 the shipped
probabilities are under-confident in 15 of 16 configurations (corrections 0.53 to 0.97); with the original prompt,
mean confidence is 0.385 against an accuracy of 0.585. The exception is the same task with option descriptions
removed, which is over-confident (1.40). On Banking77 the shipped probabilities are over-confident for 6 of 7 label
sets, and on MASSIVE for all 11 languages (1.39 to 3.80). Modern neural classifiers are usually over-confident
\citep{guo2017calibration}; here one model is under-confident on one task and over-confident on others, so neither
a single correction nor even its direction carries over from one deployment to the next. \qwen{}, by contrast, is
over-confident in all 9 of its configurations, within a narrow band (3.22 to 4.81).

Laya's own temperatures, set per number of options, do not repair this and in two regimes make it worse (grey
crosses in Figure~\ref{fig:temperature}). For 3 to 5 options the English checkpoint applies $T = 1.76$, which
over-softens: at $K = 5$ the raw logits are slightly over-confident (refit temperature 1.12), but the shipped
probabilities are under-confident (correction 0.64). For 6 to 10 options it applies no correction, and the
multilingual checkpoint ships none at all. For 11 or more options the English checkpoint ships an invalid
temperature (0.10) that Laya clamps to 0.5, which sharpens logits that are already over-confident: at $K = 77$, ECE
rises from 0.337 on the raw logits to 0.495 as shipped, and the needed correction doubles (1.96 raw, 3.92 shipped).
The same mechanism produces a checkpoint effect on MASSIVE en-US: the English checkpoint's raw logits are
under-confident (refit temperature 0.72) and the multilingual checkpoint's over-confident (1.39), but the English
checkpoint's clamped temperature for 18 options moves it to over-confident as shipped (1.43). Laya's separate
act-or-escalate head carries no usable signal in our data (AUROC 0.500 on CLINC150).

Refitting one temperature on a calibration split from the deployment is therefore necessary. Across the 35 Laya
configurations it lowers the median ECE from 0.164 as shipped (range 0.036 to 0.529) to 0.053 (range 0.013 to
0.155); with the original CLINC150 prompt ECE falls from 0.201 to 0.049. It is not always sufficient. Six
configurations remain above 0.09 after refitting, among them the intent-name prompt on CLINC150 (0.155), where one
class attracts predictions from many others and a single temperature cannot correct class-dependent errors, and the
two largest label sets on Banking77 (0.102 at $K = 40$, 0.106 at $K = 77$). In three configurations whose shipped
ECE was already low, refitting increases it slightly, since the temperature is fitted on the calibration split and
optimises likelihood rather than ECE. Recalibration leaves every prediction unchanged and alters the ranking of
confidences only slightly (Section~\ref{sec:thresholds}), so it cannot repair accuracy or the separation of right
from wrong answers.

\section{Are the Decisions Stable?}
\label{sec:stability}

\begin{figure}[t]
  \centering
  \includegraphics[width=0.49\linewidth]{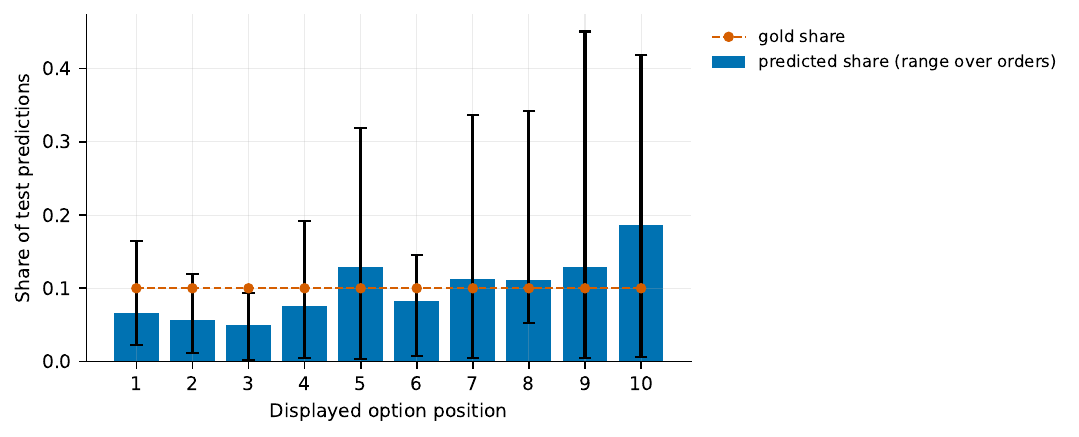}\hfill
  \includegraphics[width=0.49\linewidth]{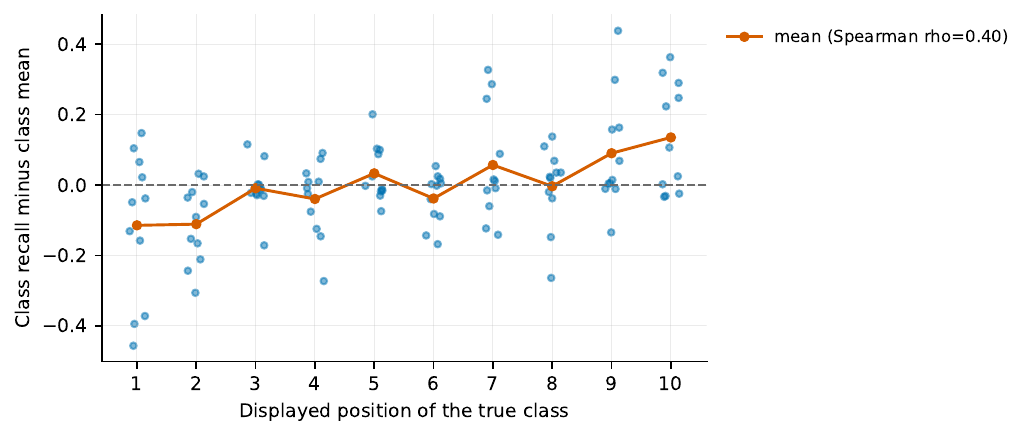}
  \caption{Option-order sensitivity of Laya on CLINC150 (11 orders of the same question). Left: share of
  predictions by displayed position (bars: mean and range over orders; dashed line: gold share of 10\%). Right:
  class recall, centred per class, against the displayed position of the true class.}
  \label{fig:position}
\end{figure}

\textbf{Option order.} We presented the same CLINC150 question with its 10 options in 11 different orders
(Figure~\ref{fig:position}). Only 28.2\% of test items receive the same prediction under all 11 orders, and two
orders agree on 61.9\% of items on average. Predictions are pulled towards the end of the list: the last displayed
option receives 18.7\% of predictions against a gold share of 10\%, while each of the first three receives 5.0 to
6.7\%. Across classes, recall rises with the displayed position of the true class (Spearman $\rho = 0.40$,
$p = 1.4\times10^{-5}$), and the variation of a class's recall across orders is a median 5.3 times larger than
binomial sampling noise. Reordering alone moves accuracy between 0.481 and 0.591. Two classes behave differently:
\emph{travel} is recalled at 0.65 to 0.71 in every order (0.8 times sampling noise), and \emph{home} fails in every
order (0.02 to 0.08), so that failure is semantic rather than positional. Prompted LLMs are known to favour labels
that appear near the end of a few-shot prompt \citep{zhao2021calibrate} and to be sensitive to the order of options
in multiple-choice questions \citep{zheng2024notrobust,pezeshkpour2024order}; a decision model that scores all
options jointly in one pass shows a similar pull towards the end of the list.

\textbf{Wording.} Across six versions of the CLINC150 prompt (four wordings of the options, and two of them again
without truncation), accuracy ranges from 0.239 to 0.585. More information does not help. Describing each domain by
its 15 intent names lowers accuracy to 0.292: \emph{auto\_and\_commute} is recalled at 0.989, while every other
class but one falls below 0.31. Giving the original descriptions in full instead of truncating them lowers accuracy
from 0.585 to 0.385. The ranking of confidences is far more stable than accuracy across these versions (AUROC
0.771 to 0.798), while the direction of miscalibration itself changes with wording (Section~\ref{sec:calibration}).

\textbf{Number of options.} On Banking77, accuracy is 0.960 with 5 intents, 0.785 to 0.880 with 10 (depending on
which 10), 0.794 with 20, 0.464 with 40 and 0.373 with all 77. The drop between 20 and 40 options coincides with
Laya's 192-token budget for the question and its options: from 40 options on, each option is cut to 4 tokens, too
few to distinguish intents that share a long prefix, such as the three \emph{card\_payment\_\ldots} intents at
$K = 77$. We observe this coincidence rather than test it by enlarging the budget on Banking77, and on CLINC150
lifting the truncation did not help (0.585 to 0.385). Which labels are chosen matters as much as how many: at
$K = 10$, a risk-controlled threshold for 0.95 accuracy automates 68.5\% of tickets for one label set and none for
the other two.

\section{Does Confidence Warn Under Shift? (RQ4)}
\label{sec:shift}

\textbf{Out-of-scope inputs.} CLINC150's out-of-scope queries fit none of the 10 domains, so a useful confidence
should drop on them; \citet{larson2019clinc} found such queries hard for every classifier they tested. With the
original prompt and refit temperature, Laya's confidence separates in-scope from out-of-scope queries with AUROC
0.75, and a threshold that keeps 95\% of in-scope queries still admits 82\% of out-of-scope ones. Across the six
prompt versions this AUROC ranges from 0.48 to 0.75, down to chance. At the operating point for 0.90 accuracy,
5.9\% of out-of-scope queries would be automated (2.1\% at 0.95, and 1.8\% with a risk-controlled threshold at
0.90).

\textbf{Languages.} On MASSIVE the multilingual checkpoint's accuracy falls from 0.671 in English to 0.56 to 0.61
in German, Spanish, French, Japanese and Chinese, 0.43 to 0.47 in Hindi and Arabic, and 0.17 to 0.22 in Swahili,
Amharic and Khmer (Figure~\ref{fig:languages}). Confidence does not fall with it: ECE rises from 0.131 in English
to 0.49 to 0.53 in the three lowest-resource languages, and the temperature needed to correct it rises from 1.39 to
3.80. This matches the degradation of calibration under distribution shift reported for other models, and their
finding that post-hoc calibration fitted on one distribution falls short on another \citep{ovadia2019trust}. On
Khmer, Laya is right on 17\% of inputs with a mean confidence of 0.69, and its predictions collapse onto a few
scenarios: \emph{qa} is recalled at 0.885, while 12 of the 18 scenarios are recalled below 0.06. A single global
temperature therefore cannot serve a multilingual deployment.

\textbf{Calibrated is not useful.} Refitting the temperature on Khmer calibration data removes the miscalibration
almost entirely (ECE 0.012 and debiased L2 error 0.000 on the matched items of Section~\ref{sec:llm}), yet the
confidence barely separates correct from incorrect predictions (AUROC 0.60), and no threshold can be certified at
0.90 accuracy. Calibration error alone would call this model trustworthy; for automation it is not useful. It is
the case anticipated in Section~\ref{sec:protocol}: a model that is calibrated but cannot rank its errors.

\section{How Does an LLM's Confidence Compare? (RQ2)}
\label{sec:llm}

\textbf{Accuracy and ranking.} Table~\ref{tab:compare} compares Laya with \qwen{}'s exact scores on matched items.
\qwen{} is more accurate on every dataset, by 6 to 34 points, and every paired interval excludes zero. Its
confidence also ranks correct above incorrect predictions better: AUROC is higher on all seven datasets,
significantly on six (the exception is German, $+0.025$, 95\% CI $[-0.004, 0.053]$). Being both more accurate and
better ranked, it certifies automation at 0.90 accuracy on six of the seven datasets, against two for Laya. It is
also 10 to 27 times slower on the same GPU (excluding Banking77 with 77 intents, where memory spill inflates its
latency).

\textbf{A predictable error.} \qwen{}'s shipped probabilities are over-confident in all nine configurations (refit
temperature 3.2 to 4.8, Figure~\ref{fig:temperature}), so the direction of its error is known in advance. It is also
less sensitive to option order. Over three orders of CLINC150, two orders agree on 84.9\% of items (Laya, over 11
orders: 61.9\%), the order-induced variation of class recall is 2.2 times sampling noise (Laya: 5.3), and recall
shows no trend with displayed position (Spearman $\rho = 0.16$, $p = 0.39$). It is not immune: 15\% of answers
change between two orders, and position 9 receives 4.4 points more predictions than its gold share. It recalls
\emph{home}, the class Laya fails in every order, at 0.83, which confirms that this failure is specific to Laya. On
Khmer it reaches 0.511 accuracy but remains strongly over-confident as shipped (ECE 0.435).

\textbf{Verbalized confidence.} Asked to state its confidence, \qwen{} almost always answers 90 or 100 in the outputs
we inspected. Its verbalized answers are more accurate than Laya's on four of the five datasets where we measured
them (on Banking77 with 77 intents they are 3.2 points lower, 95\% CI $[-0.065, 0.001]$), yet this confidence ranks
them worse: AUROC falls below Laya's on four of the five, by 0.12 to 0.25 (Khmer: $-0.03$, CI $[-0.06, 0.02]$), and
refitting a temperature leaves ECE above 0.09 on three. This agrees with the over-confidence of verbalized
confidence reported by \citet{xiong2024can}, but differs from \citet{tian2023just}, who found verbalized confidence
better calibrated than token probabilities for larger RLHF-tuned models on question answering; our setting is an
8B open model on intent classification.

\textbf{Self-consistency.} Vote shares from repeated answers yield the lowest calibration error as shipped of any
signal on every dataset (CLINC150: ECE 0.059 with 3 samples, against 0.177 for exact scores), but the worst
ranking: AUROC 0.55 to 0.72 across datasets and sample counts, significantly below Laya's on all seven datasets.
They certify no automation on any dataset at either target. The low error is an artifact of coarse votes and
smoothing rather than of better knowledge: with three samples a confidence can take only a few distinct values,
and with more samples the vote shares approach the model's over-confident probabilities, so ECE rises on three of
four datasets (CLINC150: 0.059 to 0.134 with 10 samples; Banking77 $K = 77$: 0.121 to 0.153; MASSIVE en: 0.066 to
0.079), with Banking77 $K = 10$ the exception.

\textbf{What to report.} Calibration error alone would rank self-consistency best and would call recalibrated
Khmer Laya trustworthy. A confidence signal for automation must be judged by how well it ranks decisions (AUROC,
AURC) and by how much coverage it can certify, with calibration error as a third criterion that is necessary but
not sufficient.

\begin{table}[t]
  \centering
  \caption{Laya vs \qwen{} (exact scores) on matched items. ECE as shipped; AUROC of confidence for correctness after
  refitting; certified coverage = share automated by a risk-controlled threshold for 90\% accuracy. Latency in ms per
  item on one 8~GB laptop GPU ($^\dagger$ throughput rather than single-query median; $^\ddagger$ inflated by memory
  spill). Laya = multilingual checkpoint on MASSIVE.}
  \label{tab:compare}
  \small
  \resizebox{\linewidth}{!}{%
  \begin{tabular}{lrrrrrrrrrr}
    \toprule
    & \multicolumn{2}{c}{Accuracy} & \multicolumn{2}{c}{ECE shipped} & \multicolumn{2}{c}{AUROC}
    & \multicolumn{2}{c}{Cert.\ cov.\ @0.90} & \multicolumn{2}{c}{Latency} \\
    \cmidrule(lr){2-3}\cmidrule(lr){4-5}\cmidrule(lr){6-7}\cmidrule(lr){8-9}\cmidrule(lr){10-11}
    Dataset & Laya & Qwen & Laya & Qwen & Laya & Qwen & Laya & Qwen & Laya & Qwen \\
    \midrule
    CLINC150          & 0.589 & 0.801 & 0.195 & 0.177 & 0.800 & 0.850 & 0.000 & 0.616 & 38 & 365 \\
    Banking77 $K=10$  & 0.828 & 0.890 & 0.090 & 0.092 & 0.848 & 0.931 & 0.633 & 0.898 & 15$^\dagger$ & 150 \\
    Banking77 $K=77$  & 0.372 & 0.537 & 0.494 & 0.405 & 0.699 & 0.796 & 0.000 & 0.000 & 57 & 4541$^{\dagger\ddagger}$ \\
    MASSIVE en        & 0.687 & 0.825 & 0.121 & 0.152 & 0.833 & 0.861 & 0.320 & 0.745 & 14 & 299 \\
    MASSIVE de        & 0.588 & 0.774 & 0.175 & 0.196 & 0.796 & 0.821 & 0.000 & 0.557 & 11$^\dagger$ & 301$^\dagger$ \\
    MASSIVE hi        & 0.473 & 0.721 & 0.251 & 0.247 & 0.778 & 0.835 & 0.000 & 0.405 & 12$^\dagger$ & 304$^\dagger$ \\
    MASSIVE km        & 0.173 & 0.511 & 0.516 & 0.435 & 0.605 & 0.765 & 0.000 & 0.117 & 15$^\dagger$ & 307$^\dagger$ \\
    \bottomrule
  \end{tabular}}
\end{table}

\section{Does a Confidence-Gated Cascade Pay Off? (RQ3)}
\label{sec:cascade}

\textbf{Setup.} A ticket goes to Laya first; if Laya's refit confidence reaches its threshold the ticket is
automated, otherwise it goes to \qwen{}, which automates it if its own confidence reaches its threshold, and
otherwise the ticket goes to a person. This follows the small-to-large cascade pattern of \citet{chen2023frugalgpt},
gated here on each model's own confidence, the setting analysed by \citet{jitkrittum2023cascade}. Both thresholds
are set on the shared calibration items for a target accuracy, and we compare the cascade with each model alone.
Compute per ticket is Laya's latency plus, for every ticket Laya defers, \qwen{}'s latency.

\textbf{Savings are bounded by the fast model's competence.} Table~\ref{tab:cascade} lists the operating points.
Where Laya is competent, the cascade automates nearly as much as \qwen{} alone for a fraction of its compute. At
operating points where the cascade matches or exceeds \qwen{}'s accuracy, it saves 17\% of LLM compute on CLINC150,
42\% on MASSIVE English (accuracy 0.912 against 0.888), 11\% on Hindi, and 49\% on Banking77 $K = 10$ at the 0.95
target (0.971 against 0.960). Larger savings cost accuracy: at the 0.90 target on Banking77 $K = 10$ the cascade uses
75\% less compute but reaches 0.883 against 0.919, and on German it saves 27\% at 0.7 points below \qwen{}. Where
Laya is not competent (Khmer, Banking77 with 77 intents) it automates almost nothing, and the cascade reduces to
\qwen{} plus Laya's overhead (Figure~\ref{fig:cascade}).

\textbf{With guarantees, the cascade mostly reduces to the LLM.} With risk-controlled thresholds, the error budget
is split between the two tiers, and on most datasets Laya can then certify nothing, so the cascade is \qwen{} alone
plus Laya's latency (CLINC150: 403 against 365 ms). The exceptions are the settings where Laya is strongest. At the
0.90 target, Laya certifies 59\% of Banking77 $K = 10$ tickets (cascade accuracy 0.970) and 32\% of MASSIVE English
tickets, cutting compute by 49\% and 27\% relative to \qwen{} alone under the same guarantee. In both cases the
cascade automates fewer tickets than \qwen{} alone (0.59 against 0.90, and 0.60 against 0.75): the tickets Laya
defers are the harder ones, and on them \qwen{} can certify little with its half of the error budget.

\textbf{Out-of-scope leakage.} Point thresholds let out-of-scope traffic through. On Banking77 $K = 10$ at the 0.90
target, the cascade auto-routes 47\% of queries whose intent is not among the options (\qwen{} alone: 62\%);
risk-controlled thresholds cut this to 16\%. On CLINC150 the leak is 6\% with Laya alone, 27\% with the cascade and
32\% with \qwen{} alone: a more accurate model is not a safer one for inputs it should reject.

\begin{table}[t]
  \centering
  \caption{Cascade operating points with point thresholds (target accuracy in the second column). Coverage = share
  automated; compute in ms per ticket; $\Delta$ = cascade compute relative to \qwen{} alone; Laya = share automated by
  the first tier; OOS = share of out-of-scope queries auto-routed (\qwen{} alone / cascade), where available.}
  \label{tab:cascade}
  \small
  \resizebox{\linewidth}{!}{%
  \begin{tabular}{llrrrrrrrrl}
    \toprule
    & & \multicolumn{3}{c}{\qwen{} alone} & \multicolumn{3}{c}{Cascade} & & & \\
    \cmidrule(lr){3-5}\cmidrule(lr){6-8}
    Dataset & Target & Cov. & Acc. & ms & Cov. & Acc. & ms & Laya & $\Delta$ & OOS \\
    \midrule
    CLINC150         & 0.90 & 0.799 & 0.897 & 365  & 0.755 & 0.897 & 304  & 0.269 & $-17\%$ & 0.32 / 0.27 \\
    Banking77 $K=10$ & 0.90 & 0.955 & 0.919 & 150  & 0.900 & 0.883 & 38   & 0.850 & $-75\%$ & 0.62 / 0.47 \\
    Banking77 $K=10$ & 0.95 & 0.868 & 0.960 & 150  & 0.778 & 0.971 & 76   & 0.593 & $-49\%$ & 0.38 / 0.25 \\
    Banking77 $K=77$ & 0.90 & 0.125 & 0.915 & 4541 & 0.135 & 0.911 & 4541 & 0.013 & $0\%$   & -- \\
    MASSIVE en       & 0.90 & 0.868 & 0.888 & 299  & 0.785 & 0.912 & 173  & 0.469 & $-42\%$ & -- \\
    MASSIVE de       & 0.90 & 0.683 & 0.898 & 301  & 0.684 & 0.891 & 219  & 0.311 & $-27\%$ & -- \\
    MASSIVE hi       & 0.90 & 0.543 & 0.914 & 304  & 0.542 & 0.916 & 272  & 0.145 & $-11\%$ & -- \\
    MASSIVE km       & 0.90 & 0.252 & 0.902 & 307  & 0.252 & 0.902 & 322  & 0.000 & $+5\%$  & -- \\
    \bottomrule
  \end{tabular}}
\end{table}

\section{Discussion and Recommendations}
\label{sec:discussion}

\textbf{Usable confidence is not a portable property of a model.} Whether Laya's probabilities are too high or too
low, whether its answers survive a reordering of the options, and whether its confidence separates right from wrong
all depend on the task, the prompt, the number of options and the language
(Sections~\ref{sec:calibration}--\ref{sec:shift}). Laya is trained with a proper scoring rule, which rewards
calibrated probabilities on the training distribution \citep{gneiting2007scoring}; our results show that this does
not carry over to new tasks and languages, consistent with the loss of calibration under shift observed for other
models \citep{ovadia2019trust}. Our experiments cannot tell whether a different training objective would transfer
better (Section~\ref{sec:limitations}). The LLM's error is more predictable, since it is always over-confident, but
its most intuitive confidence signals, stated confidence and agreement between samples, are the least useful for
deciding what to automate (Section~\ref{sec:llm}). Neither model's shipped probabilities can be taken at face value:
Laya's median ECE as shipped is 0.164 across its 35 configurations, and \qwen{}'s ranges from 0.09 to 0.44 across the
seven datasets.

We draw five recommendations for anyone who gates automation on model confidence.
\begin{enumerate}
  \item \textbf{Do not trust shipped probabilities.} Refit a temperature per task and per language on a labelled
        sample of the deployment's own traffic; calibration splits of 647 to 3{,}000 items were enough to fit the
        temperature in our experiments (Section~\ref{sec:calibration}).
  \item \textbf{Gate automation on risk-controlled thresholds.} Point thresholds can miss their target on new items
        and admit far more out-of-scope traffic (47\% against 16\% in the Banking77 cascade,
        Section~\ref{sec:cascade}). Certifying a target requires enough labelled items above the threshold.
  \item \textbf{Judge a confidence signal by ranking and certified coverage}, not by calibration error alone: the
        best-calibrated signals in our study were the least useful for automation
        (Sections~\ref{sec:shift} and~\ref{sec:llm}).
  \item \textbf{Test before deploying.} Evaluate a prompted classifier under reordered and reworded options and at
        the intended number of options (Section~\ref{sec:stability}).
  \item \textbf{Cascade only where the fast model can be certified.} Elsewhere a fast-model-first cascade adds
        latency without saving compute (Section~\ref{sec:cascade}).
\end{enumerate}

For providers of decision models, the audit suggests four practices: validate shipped temperatures per option count
and per language (Laya's are wrong in both directions, and its multilingual checkpoint ships none); publish
calibration per task and language rather than in aggregate; expose raw option logits, since rounded, pre-scaled
probabilities prevent independent recalibration and auditing \citep{casper2024blackbox}; and randomise option order
or document its effect on predictions. Closed models whose outputs cannot be read exactly, such as Jev
\citep{typesafe2026jev}, cannot be audited in this way at all, so their calibration claims remain unverifiable.

\section{Limitations}
\label{sec:limitations}

The audit ran on one laptop GPU with 8~GB of memory and no API budget. We state what that allowed, what we did
within it, and which claims it bounds.
\begin{itemize}
  \item \textbf{Models.} We audit one open decision model, Laya 0.3.10 (English and multilingual checkpoints), and
        one open LLM, \qwen{}, run in 4-bit precision because the full-precision model does not fit in 8~GB. Our
        conclusions about shipped probabilities concern Laya; \qwen{} serves as a reproducible reference point, not
        as a stand-in for all LLMs, and quantisation may shift its calibration. Hosted LLMs, other decision models
        and the closed Jev were not evaluated.
  \item \textbf{Self-consistency.} Generating repeated answers took about 22~s per item against 0.37~s for exact
        scoring, about 60 times slower. We therefore derived self-consistency by sampling from the exact score
        distribution, which equals temperature-1 sampling restricted to the option identifiers for single-token
        answers; it may differ from free generation, since the scored prompt ends in ``Answer:''.
  \item \textbf{Sample sizes.} The LLM was run on seeded subsamples (up to 1{,}000 calibration, 1{,}500 test and
        500 out-of-scope items per dataset), and its order analysis used three orders against Laya's eleven. We
        therefore compare the two models only on matched items with paired intervals, and compare their order
        sensitivity only through pairwise agreement.
  \item \textbf{Setting.} All results are zero-shot on public intent and scenario benchmarks (CLINC150, Banking77,
        MASSIVE). Fine-tuned models, Laya's scoring and yes/no question types, and live customer traffic were not
        tested.
  \item \textbf{Causes.} We audit released checkpoints and make no causal claim about Laya's training objective: we
        did not train Laya or compare its objective with cross-entropy training. Likewise, the accuracy drop at 40
        options coincides with the truncation of options but was not tested by enlarging the token budget on
        Banking77.
  \item \textbf{Versions.} Results are pinned to laya 0.3.10 (code identical to 0.3.9); the released toolkit reruns
        the full audit on any later version, which may behave differently.
  \item \textbf{Contamination.} Laya's developers declare Banking77 and MASSIVE as held out, and our CLINC150
        membership probe shows no clear sign of memorisation, although a small effect cannot be excluded. \qwen{}
        has probably seen these public datasets, which would favour it in comparisons with Laya.
  \item \textbf{Measurement.} Calibration error depends on binning and is typically underestimated after
        temperature scaling \citep{kumar2019verified}. We mitigate this with a debiased estimator, and base our main
        conclusions on ranking and certified coverage, which use no bins. Risk-controlled guarantees hold only when
        deployment inputs follow the calibration distribution; Section~\ref{sec:shift} shows how shift breaks this
        assumption.
  \item \textbf{Latency.} Latencies come from one laptop GPU and are comparable only within this setup; the LLM runs
        with 77 options were slowed by memory spill, which affects time but not predictions.
\end{itemize}

\section*{Broader Impact Statement}
Confidence-gated automation decides which requests a person never sees. When confidence is wrong, the cost falls
on users whose tickets are misrouted or whose urgent requests are automated, and it falls unevenly: confidence is
least reliable in low-resource languages, where Laya is confidently wrong on most inputs. Our recommendations
(Section~\ref{sec:discussion}) and open toolkit let practitioners measure these risks on their own data before
deployment. The audit uses only public datasets and no personal data.

\bibliography{references}

@misc{laya,
  author       = {{Nandakishor M} and {Convai Innovations}},
  title        = {Laya: Non-autoregressive System 1 Decision Engine (version 0.3.10)},
  year         = {2026},
  howpublished = {\url{https://github.com/NandhaKishorM/laya}},
  note         = {Software, Apache-2.0; PyPI package laya 0.3.10 (released 2026-09-23). Checkpoints
                  convaiinnovations/laya (ModernBERT-large) and convaiinnovations/laya-multilingual (mmBERT-base).
                  No accompanying paper. Accessed 2026-09-28}
}

@inproceedings{warner2025modernbert,
  title     = {Smarter, Better, Faster, Longer: A Modern Bidirectional Encoder for Fast, Memory Efficient, and Long Context Finetuning and Inference},
  author    = {Warner, Benjamin and Chaffin, Antoine and Clavi{\'e}, Benjamin and Weller, Orion and Hallstr{\"o}m, Oskar and Taghadouini, Said and Gallagher, Alexis and Biswas, Raja and Ladhak, Faisal and Aarsen, Tom and Adams, Griffin Thomas and Howard, Jeremy and Poli, Iacopo},
  booktitle = {Proceedings of the 63rd Annual Meeting of the Association for Computational Linguistics (Volume 1: Long Papers)},
  pages     = {2526--2547},
  address   = {Vienna, Austria},
  publisher = {Association for Computational Linguistics},
  year      = {2025},
  doi       = {10.18653/v1/2025.acl-long.127}
}

@inproceedings{marone2026mmbert,
  title     = {{mmBERT}: A Modern Multilingual Encoder with Annealed Language Learning},
  author    = {Marone, Marc and Weller, Orion and Fleshman, William and Yang, Eugene and Lawrie, Dawn and Van Durme, Benjamin},
  booktitle = {Proceedings of the 43rd International Conference on Machine Learning (ICML)},
  year      = {2026},
  note      = {arXiv:2509.06888}
}

@article{qwen2025qwen3,
  author  = {Yang, An and Li, Anfeng and Yang, Baosong and Zhang, Beichen and Hui, Binyuan and Zheng, Bo and Yu, Bowen and Gao, Chang and Huang, Chengen and Lv, Chenxu and others},
  title   = {Qwen3 Technical Report},
  journal = {arXiv preprint arXiv:2505.09388},
  year    = {2025}
}

@inproceedings{dettmers2023qlora,
  author    = {Dettmers, Tim and Pagnoni, Artidoro and Holtzman, Ari and Zettlemoyer, Luke},
  title     = {{QLoRA}: Efficient Finetuning of Quantized {LLMs}},
  booktitle = {Advances in Neural Information Processing Systems},
  volume    = {36},
  year      = {2023}
}

@misc{typesafe2026jev,
  author       = {{TypeSafe AI}},
  title        = {{TypeSafe AI} Emerges From Stealth With \$40{M} in Funding With New Model for Composable {AI}},
  howpublished = {Business Wire press release, 15 September 2026},
  year         = {2026},
  url          = {https://finance.yahoo.com/technology/ai/articles/typesafe-ai-emerges-stealth-40m-190000776.html},
  note         = {Accessed 2026-09-28}
}

@inproceedings{yuan2025fp32,
  title     = {Understanding and Mitigating Numerical Sources of Nondeterminism in {LLM} Inference},
  author    = {Yuan, Jiayi and Li, Hao and Ding, Xinheng and Xie, Wenya and Li, Yu-Jhe and Zhao, Wentian and Wan, Kun and Shi, Jing and Hu, Xia and Liu, Zirui},
  booktitle = {Advances in Neural Information Processing Systems (NeurIPS)},
  year      = {2025},
  note      = {Oral. arXiv:2506.09501}
}

@misc{he2025nondeterminism,
  title        = {Defeating Nondeterminism in {LLM} Inference},
  author       = {He, Horace and {Thinking Machines Lab}},
  howpublished = {Thinking Machines Lab: Connectionism (blog post), 10 September 2025},
  year         = {2025},
  url          = {https://thinkingmachines.ai/blog/defeating-nondeterminism-in-llm-inference/},
  note         = {Accessed 2026-09-28}
}

@inproceedings{casper2024blackbox,
  title     = {Black-Box Access is Insufficient for Rigorous {AI} Audits},
  author    = {Casper, Stephen and Ezell, Carson and Siegmann, Charlotte and Kolt, Noam and Curtis, Taylor Lynn and Bucknall, Benjamin and Haupt, Andreas and Wei, Kevin and Scheurer, J{\'e}r{\'e}my and Hobbhahn, Marius and Sharkey, Lee and Krishna, Satyapriya and Von Hagen, Marvin and Alberti, Silas and Chan, Alan and Sun, Qinyi and Gerovitch, Michael and Bau, David and Tegmark, Max and Krueger, David and Hadfield-Menell, Dylan},
  booktitle = {Proceedings of the 2024 ACM Conference on Fairness, Accountability, and Transparency (FAccT '24)},
  pages     = {2254--2272},
  year      = {2024},
  doi       = {10.1145/3630106.3659037}
}

@inproceedings{larson2019clinc,
  author    = {Larson, Stefan and Mahendran, Anish and Peper, Joseph J. and Clarke, Christopher and Lee, Andrew and Hill, Parker and Kummerfeld, Jonathan K. and Leach, Kevin and Laurenzano, Michael A. and Tang, Lingjia and Mars, Jason},
  title     = {An Evaluation Dataset for Intent Classification and Out-of-Scope Prediction},
  booktitle = {Proceedings of the 2019 Conference on Empirical Methods in Natural Language Processing and the 9th International Joint Conference on Natural Language Processing (EMNLP-IJCNLP)},
  pages     = {1311--1316},
  address   = {Hong Kong, China},
  publisher = {Association for Computational Linguistics},
  year      = {2019},
  doi       = {10.18653/v1/D19-1131}
}

@inproceedings{casanueva2020banking77,
  author    = {Casanueva, I{\~n}igo and Tem{\v{c}}inas, Tadas and Gerz, Daniela and Henderson, Matthew and Vuli{\'c}, Ivan},
  title     = {Efficient Intent Detection with Dual Sentence Encoders},
  booktitle = {Proceedings of the 2nd Workshop on Natural Language Processing for Conversational AI},
  pages     = {38--45},
  publisher = {Association for Computational Linguistics},
  year      = {2020},
  doi       = {10.18653/v1/2020.nlp4convai-1.5}
}

@inproceedings{fitzgerald2023massive,
  author    = {FitzGerald, Jack and Hench, Christopher and Peris, Charith and Mackie, Scott and Rottmann, Kay and Sanchez, Ana and Nash, Aaron and Urbach, Liam and Kakarala, Vishesh and Singh, Richa and Ranganath, Swetha and Crist, Laurie and Britan, Misha and Leeuwis, Wouter and Tur, Gokhan and Natarajan, Prem},
  title     = {{MASSIVE}: A 1{M}-Example Multilingual Natural Language Understanding Dataset with 51 Typologically-Diverse Languages},
  booktitle = {Proceedings of the 61st Annual Meeting of the Association for Computational Linguistics (Volume 1: Long Papers)},
  pages     = {4277--4302},
  address   = {Toronto, Canada},
  publisher = {Association for Computational Linguistics},
  year      = {2023},
  doi       = {10.18653/v1/2023.acl-long.235}
}

@article{gneiting2007scoring,
  title   = {Strictly Proper Scoring Rules, Prediction, and Estimation},
  author  = {Gneiting, Tilmann and Raftery, Adrian E.},
  journal = {Journal of the American Statistical Association},
  volume  = {102},
  number  = {477},
  pages   = {359--378},
  year    = {2007},
  doi     = {10.1198/016214506000001437}
}

@incollection{platt1999probabilistic,
  title     = {Probabilistic Outputs for Support Vector Machines and Comparisons to Regularized Likelihood Methods},
  author    = {Platt, John C.},
  booktitle = {Advances in Large Margin Classifiers},
  editor    = {Smola, Alexander J. and Bartlett, Peter and Sch{\"o}lkopf, Bernhard and Schuurmans, Dale},
  pages     = {61--74},
  publisher = {MIT Press},
  year      = {1999}
}

@article{brier1950,
  author  = {Brier, Glenn W.},
  title   = {Verification of Forecasts Expressed in Terms of Probability},
  journal = {Monthly Weather Review},
  volume  = {78},
  number  = {1},
  pages   = {1--3},
  year    = {1950}
}

@inproceedings{naeini2015ece,
  author    = {Naeini, Mahdi Pakdaman and Cooper, Gregory F. and Hauskrecht, Milos},
  title     = {Obtaining Well Calibrated Probabilities Using {Bayesian} Binning},
  booktitle = {Proceedings of the AAAI Conference on Artificial Intelligence},
  volume    = {29},
  number    = {1},
  pages     = {2901--2907},
  year      = {2015},
  doi       = {10.1609/aaai.v29i1.9602}
}

@inproceedings{guo2017calibration,
  title     = {On Calibration of Modern Neural Networks},
  author    = {Guo, Chuan and Pleiss, Geoff and Sun, Yu and Weinberger, Kilian Q.},
  booktitle = {Proceedings of the 34th International Conference on Machine Learning},
  series    = {Proceedings of Machine Learning Research},
  volume    = {70},
  pages     = {1321--1330},
  publisher = {PMLR},
  year      = {2017}
}

@inproceedings{kumar2019verified,
  author    = {Kumar, Ananya and Liang, Percy and Ma, Tengyu},
  title     = {Verified Uncertainty Calibration},
  booktitle = {Advances in Neural Information Processing Systems},
  volume    = {32},
  year      = {2019}
}

@inproceedings{nixon2019measuring,
  author    = {Nixon, Jeremy and Dusenberry, Michael W. and Zhang, Linchuan and Jerfel, Ghassen and Tran, Dustin},
  title     = {Measuring Calibration in Deep Learning},
  booktitle = {Proceedings of the IEEE/CVF Conference on Computer Vision and Pattern Recognition (CVPR) Workshops},
  pages     = {38--41},
  year      = {2019}
}

@inproceedings{ovadia2019trust,
  author    = {Ovadia, Yaniv and Fertig, Emily and Ren, Jie and Nado, Zachary and Sculley, D. and Nowozin, Sebastian and Dillon, Joshua V. and Lakshminarayanan, Balaji and Snoek, Jasper},
  title     = {Can You Trust Your Model's Uncertainty? Evaluating Predictive Uncertainty Under Dataset Shift},
  booktitle = {Advances in Neural Information Processing Systems},
  volume    = {32},
  year      = {2019}
}

@inproceedings{geifman2017selective,
  author    = {Geifman, Yonatan and El-Yaniv, Ran},
  title     = {Selective Classification for Deep Neural Networks},
  booktitle = {Advances in Neural Information Processing Systems},
  volume    = {30},
  year      = {2017}
}

@inproceedings{geifman2019bias,
  author    = {Geifman, Yonatan and Uziel, Guy and El-Yaniv, Ran},
  title     = {Bias-Reduced Uncertainty Estimation for Deep Neural Classifiers},
  booktitle = {International Conference on Learning Representations (ICLR)},
  year      = {2019}
}

@inproceedings{hendrycks2017baseline,
  author    = {Hendrycks, Dan and Gimpel, Kevin},
  title     = {A Baseline for Detecting Misclassified and Out-of-Distribution Examples in Neural Networks},
  booktitle = {International Conference on Learning Representations (ICLR)},
  year      = {2017}
}

@article{clopper1934,
  author  = {Clopper, C. J. and Pearson, E. S.},
  title   = {The Use of Confidence or Fiducial Limits Illustrated in the Case of the Binomial},
  journal = {Biometrika},
  volume  = {26},
  number  = {4},
  pages   = {404--413},
  year    = {1934},
  doi     = {10.2307/2331986}
}

@article{angelopoulos2025ltt,
  author  = {Angelopoulos, Anastasios N. and Bates, Stephen and Cand{\`e}s, Emmanuel J. and Jordan, Michael I. and Lei, Lihua},
  title   = {Learn then Test: Calibrating Predictive Algorithms to Achieve Risk Control},
  journal = {The Annals of Applied Statistics},
  volume  = {19},
  number  = {2},
  pages   = {1641--1662},
  year    = {2025},
  doi     = {10.1214/24-AOAS1998}
}

@book{efron1993bootstrap,
  author    = {Efron, Bradley and Tibshirani, Robert J.},
  title     = {An Introduction to the Bootstrap},
  series    = {Monographs on Statistics and Applied Probability},
  volume    = {57},
  publisher = {Chapman \& Hall},
  address   = {New York},
  year      = {1993}
}

@book{davison1997bootstrap,
  author    = {Davison, A. C. and Hinkley, D. V.},
  title     = {Bootstrap Methods and their Application},
  publisher = {Cambridge University Press},
  address   = {Cambridge},
  year      = {1997},
  doi       = {10.1017/CBO9780511802843}
}

@article{virtanen2020scipy,
  author  = {Virtanen, Pauli and Gommers, Ralf and Oliphant, Travis E. and Haberland, Matt and Reddy, Tyler and Cournapeau, David and Burovski, Evgeni and Peterson, Pearu and Weckesser, Warren and Bright, Jonathan and others},
  title   = {{SciPy} 1.0: Fundamental Algorithms for Scientific Computing in {Python}},
  journal = {Nature Methods},
  volume  = {17},
  number  = {3},
  pages   = {261--272},
  year    = {2020},
  doi     = {10.1038/s41592-019-0686-2}
}

@article{kadavath2022know,
  author  = {Kadavath, Saurav and Conerly, Tom and Askell, Amanda and Henighan, Tom and Drain, Dawn and Perez, Ethan and others},
  title   = {Language Models (Mostly) Know What They Know},
  journal = {arXiv preprint arXiv:2207.05221},
  year    = {2022}
}

@inproceedings{tian2023just,
  author    = {Tian, Katherine and Mitchell, Eric and Zhou, Allan and Sharma, Archit and Rafailov, Rafael and Yao, Huaxiu and Finn, Chelsea and Manning, Christopher D.},
  title     = {Just Ask for Calibration: Strategies for Eliciting Calibrated Confidence Scores from Language Models Fine-Tuned with Human Feedback},
  booktitle = {Proceedings of the 2023 Conference on Empirical Methods in Natural Language Processing},
  pages     = {5433--5442},
  address   = {Singapore},
  publisher = {Association for Computational Linguistics},
  year      = {2023},
  doi       = {10.18653/v1/2023.emnlp-main.330}
}

@inproceedings{xiong2024can,
  author    = {Xiong, Miao and Hu, Zhiyuan and Lu, Xinyang and Li, Yifei and Fu, Jie and He, Junxian and Hooi, Bryan},
  title     = {Can {LLMs} Express Their Uncertainty? An Empirical Evaluation of Confidence Elicitation in {LLMs}},
  booktitle = {The Twelfth International Conference on Learning Representations (ICLR)},
  year      = {2024}
}

@inproceedings{wang2023selfconsistency,
  author    = {Wang, Xuezhi and Wei, Jason and Schuurmans, Dale and Le, Quoc V. and Chi, Ed H. and Narang, Sharan and Chowdhery, Aakanksha and Zhou, Denny},
  title     = {Self-Consistency Improves Chain of Thought Reasoning in Language Models},
  booktitle = {The Eleventh International Conference on Learning Representations (ICLR)},
  year      = {2023}
}

@article{chen2023frugalgpt,
  author  = {Chen, Lingjiao and Zaharia, Matei and Zou, James},
  title   = {{FrugalGPT}: How to Use Large Language Models While Reducing Cost and Improving Performance},
  journal = {Transactions on Machine Learning Research},
  year    = {2024},
  url     = {https://openreview.net/forum?id=cSimKw5p6R}
}

@inproceedings{jitkrittum2023cascade,
  title     = {When Does Confidence-Based Cascade Deferral Suffice?},
  author    = {Jitkrittum, Wittawat and Gupta, Neha and Menon, Aditya Krishna and Narasimhan, Harikrishna and Rawat, Ankit Singh and Kumar, Sanjiv},
  booktitle = {Advances in Neural Information Processing Systems},
  volume    = {36},
  year      = {2023}
}

@inproceedings{rabanser2025gatekeeper,
  title     = {Gatekeeper: Improving Model Cascades Through Confidence Tuning},
  author    = {Rabanser, Stephan and Rauschmayr, Nathalie and Kulshrestha, Achin and Poklukar, Petra and Jitkrittum, Wittawat and Augenstein, Sean and Wang, Congchao and Tombari, Federico},
  booktitle = {Advances in Neural Information Processing Systems (NeurIPS)},
  year      = {2025},
  note      = {arXiv:2502.19335}
}

@article{moslem2026routing,
  title   = {Dynamic Model Routing and Cascading for Efficient {LLM} Inference: A Survey},
  author  = {Moslem, Yasmin and Kelleher, John D.},
  journal = {Transactions on Machine Learning Research},
  year    = {2026},
  note    = {arXiv:2603.04445}
}

@misc{kotte2026ucci,
  title  = {{UCCI}: Calibrated Uncertainty for Cost-Optimal {LLM} Cascade Routing},
  author = {Kotte, Varun},
  year   = {2026},
  note   = {arXiv:2605.18796}
}

@misc{shen2026certified,
  title  = {Provable Limits and Certified Deferral for Verbalized Uncertainty in Small Language Models},
  author = {Shen, Jianru},
  year   = {2026},
  note   = {arXiv:2608.05064. Accepted at MIWAI 2026}
}

@misc{zhang2026cauc,
  title  = {Calibration-Aware Uncertainty Cascades for Efficient Heterogeneous Model Collaboration},
  author = {Zhang, Yilin and Jiang, Han and Xu, Cai and Liu, Ying and Zhao, Wei},
  year   = {2026},
  note   = {arXiv:2609.11446}
}

@inproceedings{zhao2021calibrate,
  author    = {Zhao, Zihao and Wallace, Eric and Feng, Shi and Klein, Dan and Singh, Sameer},
  title     = {Calibrate Before Use: Improving Few-Shot Performance of Language Models},
  booktitle = {Proceedings of the 38th International Conference on Machine Learning},
  series    = {Proceedings of Machine Learning Research},
  volume    = {139},
  pages     = {12697--12706},
  publisher = {PMLR},
  year      = {2021}
}

@inproceedings{zheng2024notrobust,
  author    = {Zheng, Chujie and Zhou, Hao and Meng, Fandong and Zhou, Jie and Huang, Minlie},
  title     = {Large Language Models Are Not Robust Multiple Choice Selectors},
  booktitle = {International Conference on Learning Representations (ICLR)},
  year      = {2024}
}

@inproceedings{pezeshkpour2024order,
  author    = {Pezeshkpour, Pouya and Hruschka, Estevam},
  title     = {Large Language Models Sensitivity to The Order of Options in Multiple-Choice Questions},
  booktitle = {Findings of the Association for Computational Linguistics: NAACL 2024},
  pages     = {2006--2017},
  address   = {Mexico City, Mexico},
  publisher = {Association for Computational Linguistics},
  year      = {2024}
}

@misc{narkhede2026trustgate,
  author       = {Narkhede, Nikhilesh},
  title        = {{TrustGate}: calibration audit and confidence-gated triage for System One decision models},
  year         = {2026},
  publisher    = {Zenodo},
  note         = {Software, version 0.1.0},
  doi          = {10.5281/zenodo.24692723},
  howpublished = {\url{https://doi.org/10.5281/zenodo.24692723}}
}
\bibliographystyle{tmlr}

\appendix
\section{Prompts and option descriptions}
\label{app:prompts}
Laya receives each question as an instruction and a set of named options with descriptions.
Table~\ref{tab:clinc_options} gives the instruction and descriptions of the original CLINC150 prompt. The six CLINC150
prompt versions of Section~\ref{sec:stability} are these descriptions, the option labels alone, an independent
rewording of the descriptions, and the 15 intent names of each domain, with the first and the last of these also run
with a 512-token budget, so that options are not truncated; option reorderings are separate configurations. The
MASSIVE scenario descriptions and all other versions are distributed with the code (\texttt{configs/questions/}).
\qwen{} receives a system prompt (``You are a precise classifier. Pick the single best option for the message.''),
the instruction, the options listed with identifiers, the message, and one of two requests: ``Reply with the option
identifier only.'' (exact scores and self-consistency) or ``Reply exactly in the form
`\texttt{<identifier> | <confidence>}', where confidence is a number from 0 to 100: your probability that the answer
is correct.'' (verbalized). Exact scores are read after the prefix ``Answer:''.

\begin{table}[h]
  \centering
  \caption{Laya's instruction and option descriptions for CLINC150 (original prompt). With the 192-token budget each
  option is cut to 17 tokens (they are 27 to 35 tokens long), so Laya sees only the beginning of each description.}
  \label{tab:clinc_options}
  \small
  \begin{tabular}{@{}lp{0.74\linewidth}@{}}
    \toprule
    \multicolumn{2}{@{}l}{\emph{Instruction:} Which domain does this request to a virtual assistant belong to?} \\
    \midrule
    Option & Description \\
    \midrule
    banking & bank accounts: balances, transfers, transactions, bills and payments, PINs, routing numbers, blocked or frozen accounts, fraud \\
    credit\_cards & credit cards: limits, APR, rewards, card applications, lost, damaged or declined cards, credit score, foreign fees \\
    kitchen\_and\_dining & food and restaurants: recipes, ingredients, calories and nutrition, cooking time, restaurant reviews and reservations \\
    home & personal organizer and home: music, playlists, reminders, calendar, to-do and shopping lists, online orders, smart home devices \\
    auto\_and\_commute & cars and getting around: directions, traffic, distance, rideshare, gas, mileage, tires, oil changes, car maintenance \\
    travel & travel: flights, hotels, car rental, visas, vaccines, luggage, exchange rates, time zones, translation, travel alerts \\
    utility & everyday tools: weather, time, date, alarms, timers, calls and texts, calculator, definitions, spelling, unit conversion, dice and coins \\
    work & job and workplace: paid time off, payday, income, taxes, W-2, 401k, insurance, direct deposit, meetings, holidays \\
    small\_talk & chit-chat with the assistant: greetings, thanks, goodbyes, jokes, fun facts, questions about the assistant itself \\
    meta & controlling the assistant: confirming or declining, cancel, repeat, change its name, voice, volume, speed, accent or language, reset settings, sync devices \\
    \bottomrule
  \end{tabular}
\end{table}

\section{Implementation details}
\label{app:implementation}
\textbf{Exact Laya outputs.} In laya 0.3.10 the shipped temperature and the four-decimal rounding are both applied in
the answer-decoding step of \texttt{Agent.predict\_batch} (\texttt{laya/agent.py}); the code of 0.3.10 is identical
to 0.3.9 and the checkpoints are unchanged. Raw logits are read through the internal steps of Laya's batch prediction and checked
on every run against the public API (maximum absolute difference $5\times10^{-5}$ in fp32). In bf16 the difference
was 0.0106, because reduction order depends on how much padding a batch carries; all reported results use fp32. The
bf16 run agrees with fp32 to two or three decimals (accuracy 0.583 vs 0.585; ECE as shipped 0.199 vs 0.201).

\textbf{Temperature fitting.} Equation~\ref{eq:temperature} is minimised over $\log T$ with SciPy's bounded
scalar minimiser (Brent's method, tolerance $10^{-5}$) \citep{virtanen2020scipy}; searching over $\log T$ treats
halving and doubling the temperature symmetrically.

\textbf{Exact LLM option scores.} For each item we tokenise the prompt followed by every option identifier, build a
trie over the continuation tokens, run one forward pass per trie level without padding, and sum log-probabilities
along each path. Identifiers must be prefix-free: with identifiers 1 to 77, the probability of ``1'' would absorb that
of ``10'' to ``19''; zero-padded identifiers (01 to 77) avoid this, and the implementation refuses non-prefix-free
sets.

\textbf{Derived self-consistency.} For each item we draw $n$ identifiers from the exact score distribution with a
fixed seed and form vote shares with additive smoothing ($\alpha = 0.05$); ties go to the first sampled answer.

\textbf{Risk-controlled thresholds.} Candidate thresholds are the distinct values among 50 quantiles of the
calibration confidences ($m \le 50$ candidates). For each candidate we compute the one-sided Clopper-Pearson lower
bound on the accuracy of the automated items at level $\delta/m$ (and $\delta/(2m)$ for each tier of a cascade) and
choose the lowest threshold whose bound reaches the
target.

\section{Contamination check}
\label{app:contamination}
Laya's repository declares Banking77 and MASSIVE as held out and a customer-support ticket dataset as used in
training; we verified these declarations against the repository and did not use the latter. CLINC150 is not
mentioned. As a membership probe we compare Laya's accuracy on a sample of CLINC150's training split with its test
accuracy: the gap is 0.023 (95\% CI $[0.000, 0.046]$), too small to indicate memorisation, although a small effect
cannot be excluded.

\section{Additional results}
\label{app:full}
Per-configuration results for every experiment, including raw logits, are released with the code.

\begin{figure}[h]
  \centering
  \includegraphics[width=\linewidth]{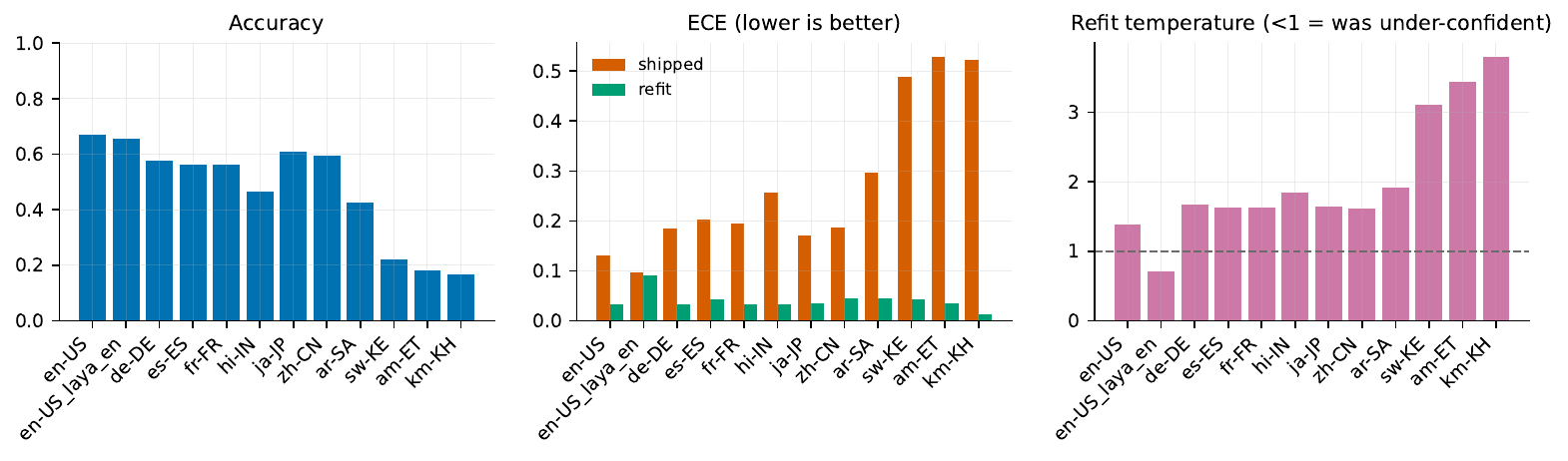}
  \caption{Laya (multilingual checkpoint) on MASSIVE in 11 languages: accuracy, ECE as shipped and after refitting,
  and the refit temperature. Accuracy falls with language resources while confidence does not, so over-confidence
  and the required correction grow.}
  \label{fig:languages}
\end{figure}

\begin{figure}[h]
  \centering
  \includegraphics[width=\linewidth]{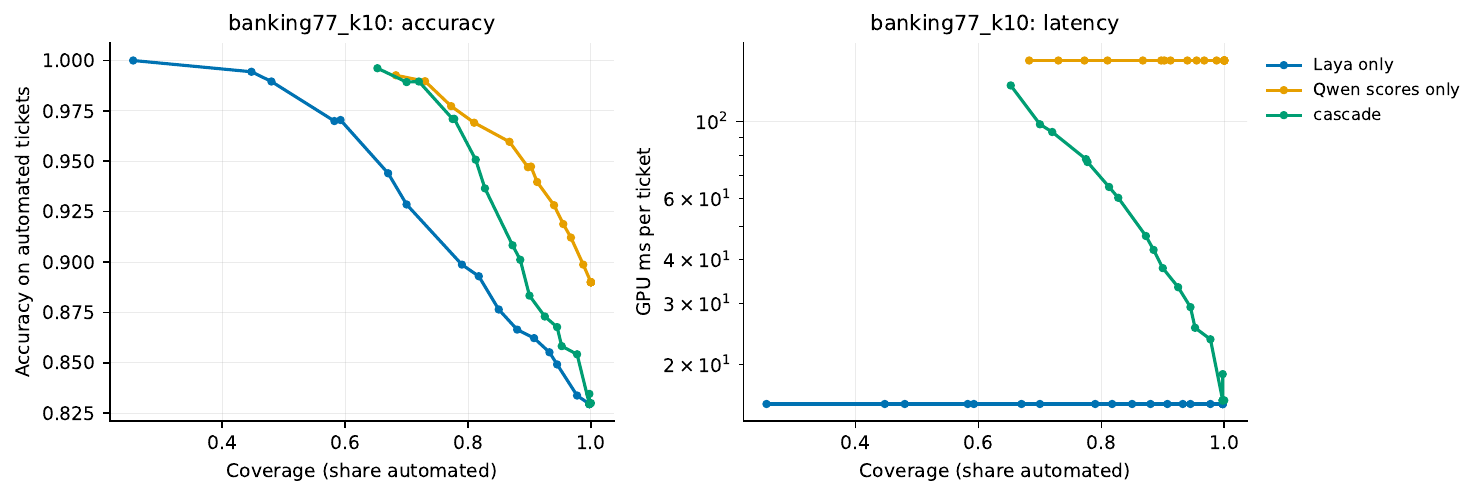}
  \caption{Cascade on Banking77 ($K=10$): accuracy (left) and compute per ticket (right) against coverage, as the
  target accuracy varies from 0.80 to 0.99. The cascade tracks \qwen{}'s accuracy at a fraction of its compute.}
  \label{fig:cascade}
\end{figure}

\begin{figure}[h]
  \centering
  \includegraphics[width=\linewidth]{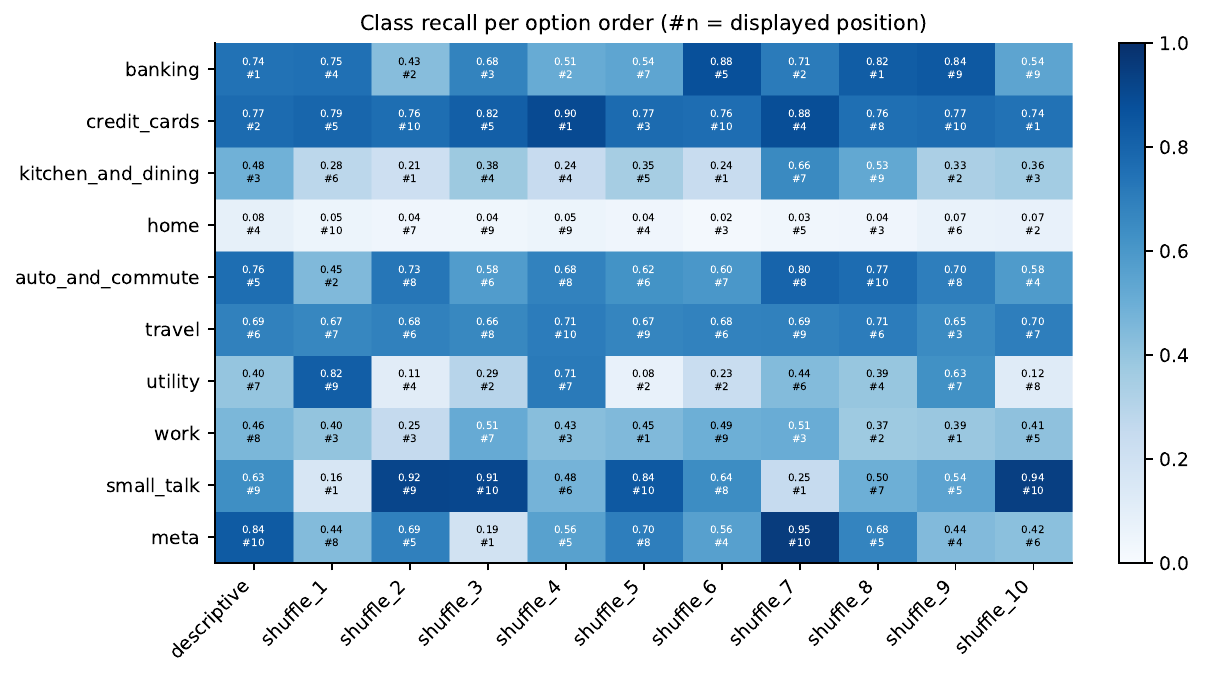}
  \caption{Laya on CLINC150: recall of each class under each of 11 option orders (number = displayed position).}
\end{figure}

\begin{figure}[h]
  \centering
  \includegraphics[width=\linewidth]{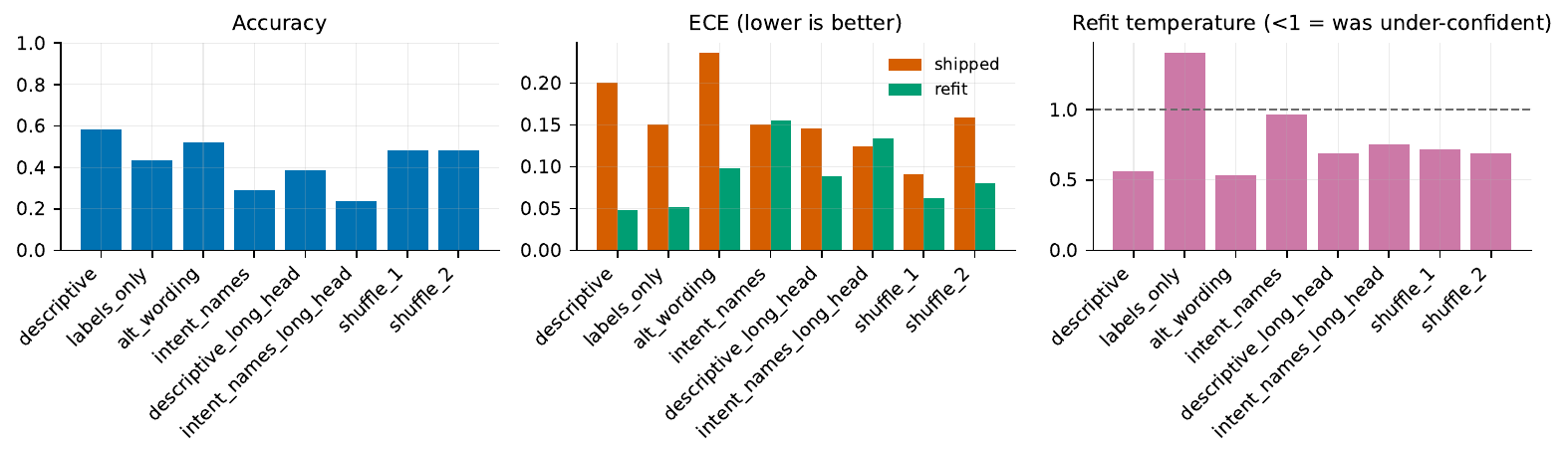}
  \caption{Laya on CLINC150 under six prompt versions and two option orders: accuracy, ECE (shipped and refit) and
  refit temperature.}
\end{figure}

\begin{figure}[h]
  \centering
  \includegraphics[width=\linewidth]{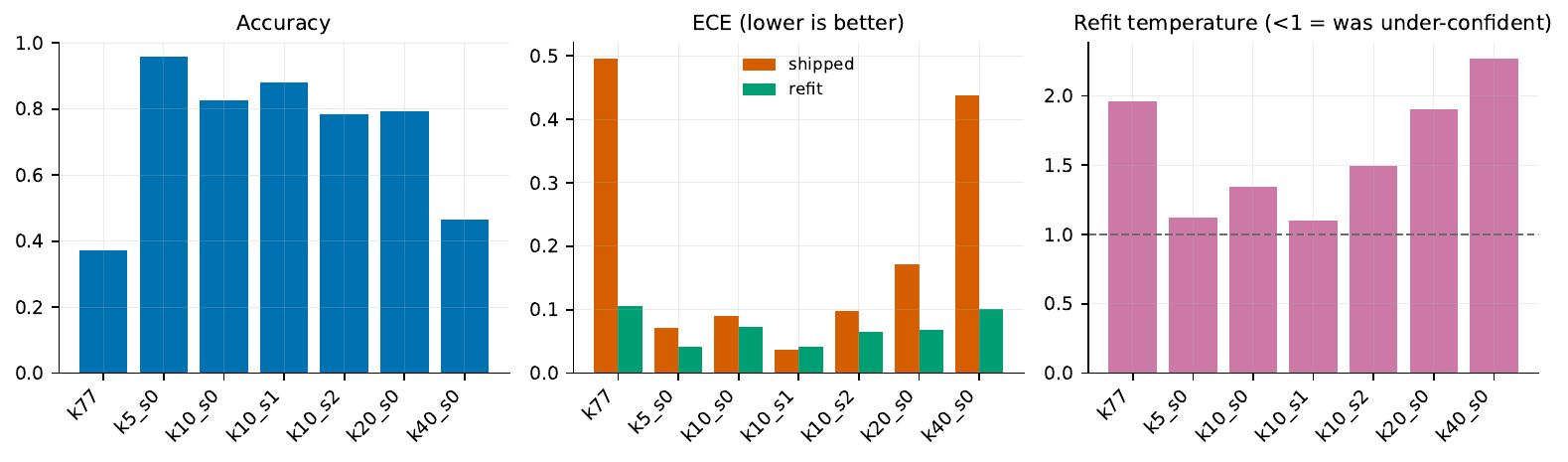}
  \caption{Laya on Banking77 as the number of intents grows from 5 to 77.}
\end{figure}

\begin{figure}[h]
  \centering
  \includegraphics[width=\linewidth]{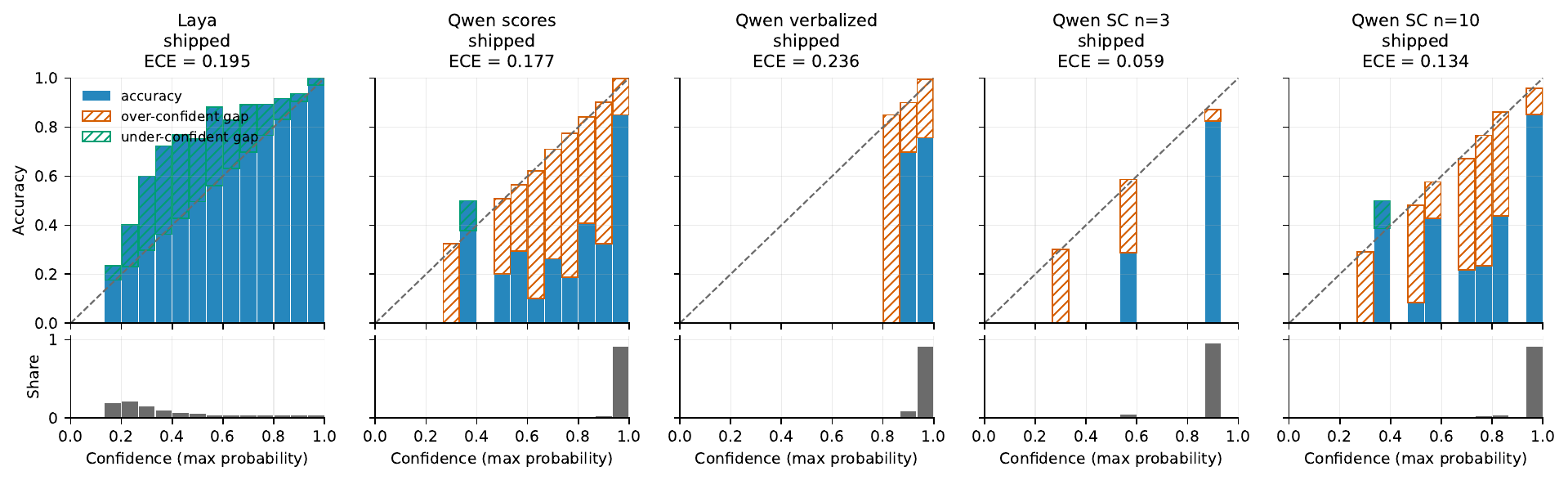}
  \caption{Reliability diagrams on CLINC150 (matched items, shipped probabilities) for every method.}
\end{figure}

\begin{figure}[h]
  \centering
  \includegraphics[width=\linewidth]{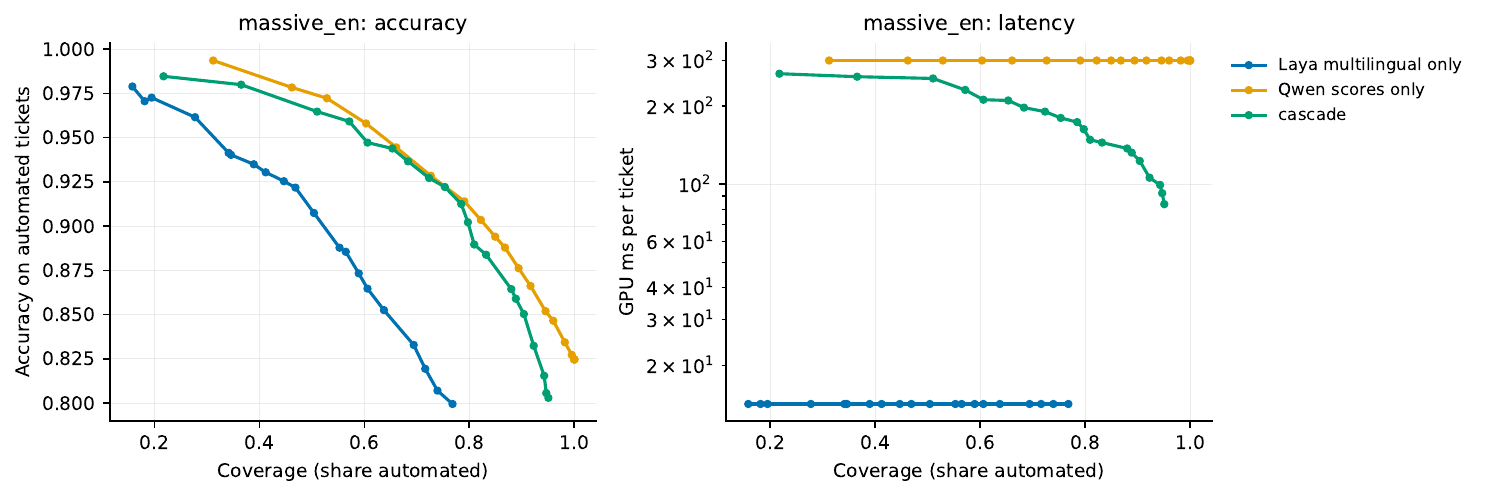}
  \caption{Cascade on MASSIVE English: accuracy and compute per ticket against coverage.}
\end{figure}

\end{document}